\documentclass[journal]{IEEEtran}
\usepackage{amssymb}
\usepackage[subfigure]{graphfig}
\usepackage{amsmath}
\usepackage{amsfonts}
\usepackage{graphicx}
\usepackage{epsfig}
\usepackage{cases}
\usepackage{colortbl}
\usepackage{array,color}
\usepackage{algorithm}
\usepackage{algorithmic}
\usepackage{multirow}
\usepackage{color}
\usepackage[table]{xcolor}

\usepackage{pifont}
\usepackage{multirow}
\usepackage{comment}

\usepackage{array}
\newcolumntype{I}{!{\vrule width 3pt}}
\newlength\savedwidth

\newlength\savewidth

\ifCLASSINFOpdf
\else
\fi
\begin{document}
%
\title{PMVSplat: Pyramidal Multi-View Stereo-Based Generalizable 3D Gaussian Splatting}
%
%
%

\author{Shu~Chen
       and~Mengze~Jia
\thanks{S.~Chen and M.~Jia are with the School of Computer Science, Xiangtan University, Xiangtan, China (e-mail: csu\_cs@163.com;  202421633148@smail.xtu.edu.cn.)}
}
\maketitle

\begin{abstract}
Generalizable 3D Gaussian splatting (3DGS) methods have demonstrated remarkable performance in novel view synthesis, achieving fast rendering speed and high image quality without requiring per-scene optimization. However, their performance degrades significantly when applied to scenes containing large textureless regions, due to ambiguities arising from similar color distributions. To address this limitation, we propose PMVSplat, a pyramidal multi-view stereo (MVS)-based generalizable 3D Gaussian splatting framework that synthesizes novel views in a coarse-to-fine manner. Specifically, multi-scale cost volumes are constructed to formulate multi-resolution 3DGS representations, which are used to render novel views at different scales. To effectively transfer prior knowledge from coarse to fine scales, an online knowledge distillation strategy is introduced to constrain the feature distribution at finer scales to be consistent with that at coarser scales. Furthermore, to enable scale-invariant feature matching, PMVSplat performs cross-scale feature matching during cost volume construction. Experimental results on six mainstream datasets demonstrate the superior generalization capability of the proposed method across diverse scenes.
  Code is available at {\color{blue}https://github.com/XTU-PR-LAB/PMVSplat.}
\end{abstract}


%
\IEEEpeerreviewmaketitle

\section{Introduction}
\label{sec:intro}

Novel View Synthesis (NVS) aims to generate photorealistic novel viewpoints from a limited set of observed images and has broad applications in virtual reality, augmented reality, and scene visualization. Early learning-based approaches, including Scene Representation Networks (SRN) \cite{VincentSitzmann2019}, Neural Radiance Fields (NeRF) \cite{BenMildenhall2020}, and Light Field Networks (LFN) \cite{VincentSitzmann2021}, have demonstrated impressive rendering quality. However, these methods typically suffer from either high computational cost or limited rendering efficiency, which restricts their practicality in real-world applications. Recently, 3D Gaussian Splatting (3DGS) \cite{BernhardKerbl2023, FengWang2026, ZetianSong2026, BertRamlot2026} has emerged as an efficient alternative by representing scenes with explicit 3D Gaussian primitives and leveraging a differentiable tile-based rasterizer to enable real-time rendering.

To further improve scalability, generalizable 3DGS methods adopt a feed-forward formulation that captures generic scene priors and enables novel view synthesis without per-scene optimization. Despite their strong performance, these methods remain challenged in weakly textured or textureless regions. Similar to traditional multi-view stereo (MVS) approaches, 3DGS relies heavily on photometric consistency across views to optimize Gaussian parameters, including position, scale, and opacity. In the presence of low-texture regions, repetitive patterns, or illumination variations, photometric ambiguity can lead to inaccurate geometry initialization, floating Gaussians, and over-smoothed or distorted reconstructions. To address these issues, recent works incorporate additional geometric or semantic priors, such as monocular depth supervision \cite{LihanJiang2025}, multi-view geometric constraints \cite{YifanLiu2025}, or structural regularization terms \cite{TaoLu2024}. However, these approaches introduce extra modules or external priors \cite{YuesongWang2023}, whose inaccuracies may propagate and negatively impact rendering quality.

\begin{figure*}[tbp]
  \centering
  \includegraphics[width=1.0\textwidth]{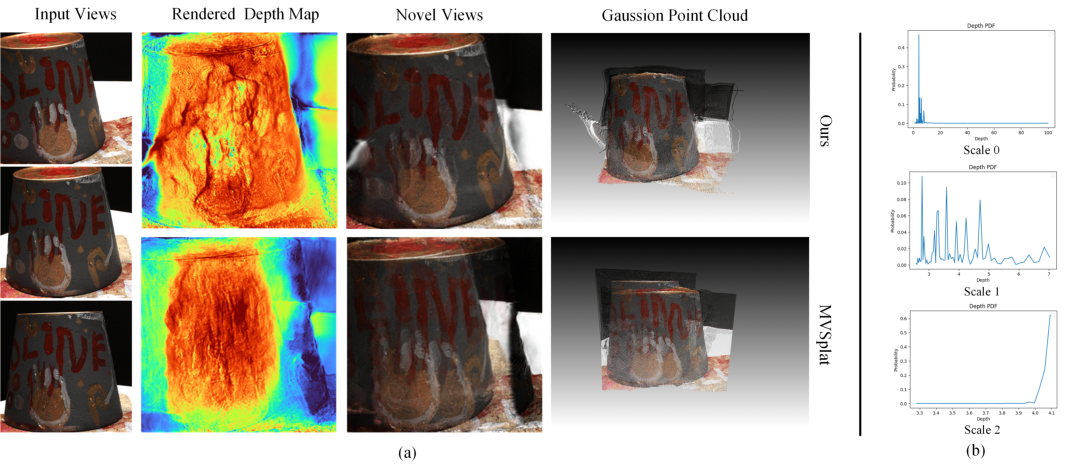}
  \caption{Visual comparison between the proposed method (PMVSplat) and MVSplat on the DTU dataset, along with an
illustration of the coarse-to-fine novel view synthesis framework. (a) Rendered novel views, depth maps, and Gaussian point
clouds produced by both methods. PMVSplat consistently outperforms its baseline (MVSplat), particularly in weakly textured
regions. (b) Estimated depth probability density functions (PDFs) of a pixel in the novel view across different scales in a coarseto-
fine manner. As shown, the PDFs progressively converge to a stable mode, demonstrating that the proposed coarse-to-fine
strategy effectively reduces depth uncertainty and enhances robustness.
}\label{f1}
\end{figure*}

To overcome these limitations, inspired by pyramidal feature tracking \cite{JeanYves1999}, we propose a coarse-to-fine novel view synthesis framework that mitigates photometric ambiguity, as shown in Figure \ref{f1}. Specifically, we construct multi-scale 3D cost volume pyramids to encode cross-view feature similarities for estimating 3D Gaussian primitive parameters. Novel views are then synthesized progressively at increasing resolutions using the predicted parameters at each scale. To fully exploit coarse-level geometric priors, we introduce an online knowledge distillation strategy that enforces consistency between feature distributions across scales. Since coarse-scale representations primarily capture global scene structure, they help suppress ambiguities in weak-texture regions and guide finer-scale optimization toward the neighborhood of the ground truth. Furthermore, to achieve scale-invariant feature matching, we perform cross-scale cost volume construction by matching features at the current scale against those at all pyramid levels using dot product, and retain the maximum response as the final cost.

We evaluate our method on widely used benchmarks, including RealEstate10K \cite{TinghuiZhou2018}, ACID \cite{AndrewLiu2021}, NeRF Synthetic \cite{BenMildenhall2020}, Tanks and Temples \cite{ArnoKnapitsch2017}, DTU \cite{HenrikAanæs2016}, and ScanNet \cite{AngelaDai2017}. Extensive experiments demonstrate that our approach consistently outperforms existing generalizable methods due to the proposed coarse-to-fine strategy.

Our contributions are summarized as follows:

1. We incorporate a pyramidal MVS mechanism into feed-forward Gaussian parameter prediction, alleviating matching ambiguity in textureless regions.

2. We introduce a cross-scale max-aggregation strategy that retains the strongest matching responses across different scales, enhancing the robustness of feature matching to scale variations.

3. We propose online feature-distribution distillation across Gaussian prediction scales, explicitly transferring priors learned at coarse scales to finer scales to facilitate coarse-to-fine Gaussian prediction.

\section{Related Work}
\label{sec:related_work}

\subsection{Multi-View Stereo (MVS)}

Multi-View Stereo (MVS) constitutes a fundamental class of methods for reconstructing dense 3D geometry from multiple calibrated images. Traditional MVS pipelines \cite{Johannes2016}, \cite{Johannes2016-2} establish cross-view correspondences via patch matching or cost-volume-based formulations, followed by depth estimation and dense surface reconstruction. More recently, learning-based approaches, particularly transformer-enhanced PatchMatch variants \cite{QingshanXu2020}, \cite{QingshanXu2023}, have substantially improved robustness and scalability by enabling richer feature aggregation and global context modeling beyond handcrafted heuristics. Representative methods such as MVSNet \cite{YaoYao2018} and its extensions \cite{ShaoqianWang2022}, \cite{XiaofengWang2022} employ plane sweeping to construct a 3D cost volume, within which aggregated multi-view features implicitly encode scene geometry, leading to notable gains in reconstruction accuracy. Despite these advances, modern learning-based MVS methods still exhibit inherent limitations. They remain sensitive to wide-baseline or sparse-view settings, where consistent correspondence establishment becomes unreliable, and continue to rely on accurate camera calibration and sufficient view overlap. Moreover, in textureless or weakly textured regions, feature-matching-based cost volumes often lose discriminative power, resulting in incomplete or noisy depth estimates. Unlike methods relying on a single-scale cost volume, we construct a multi-scale 3D cost-volume pyramid to encode cross-view feature similarities at different resolutions, facilitating more robust geometric reasoning under challenging conditions. Beyond conventional multi-scale MVS methods that primarily target depth estimation, our approach extends multi-scale reasoning to full 3D Gaussian parameter prediction within a coarse-to-fine feed-forward framework, further guided by cross-scale distillation.

\subsection{Generalizable 3DGS}

3D Gaussian Splatting (3DGS) \cite{BernhardKerbl2023} introduces an explicit point-based scene representation that models geometry and appearance using collections of 3D Gaussian primitives, enabling high-quality real-time rendering. Early 3DGS approaches focus on per-scene optimization, where Gaussian parameters are iteratively fitted to individual scenes. To eliminate costly test-time optimization and improve scalability, recent efforts have explored generalizable 3DGS frameworks \cite{YunsongWang2024}, \cite{ZixinZou2024}, \cite{DavidCharatan2024}, which directly predict Gaussian parameters from multi-view image features. MVSplat \cite{YuedongChen2024} predicts per-view depths via cost volumes and unprojects them to initialize Gaussian centers, while MVSGaussian \cite{TianqiLiu2024} leverages MVS-derived geometry priors and pixel-aligned features to regress Gaussian parameters, achieving real-time rendering with significantly improved efficiency over vanilla 3DGS. However, these methods remain tightly coupled to the reliability of MVS depth estimation, causing geometry errors to propagate into the Gaussian representation under sparse views, wide baselines, or weak-texture conditions. 

More recent works attempt to relax these constraints: GGRt \cite{HaoLi2024} jointly estimates relative camera poses and Gaussian parameters to reduce pose supervision, yet residual pose ambiguities may persist under extreme viewpoint variations. Epipolar-Free 3DGS \cite{ZhiyuanMin2024} removes explicit epipolar constraints to better handle occlusions and limited view overlap, but introduces increased model complexity and relies on large-scale pretraining for stable cross-view alignment. Domain-specific approaches such as GPS-Gaussian \cite{ShunyuanZheng2024} regress Gaussian parameters in a feed-forward manner for particular object categories (e.g., humans), but often require extensive domain-specific data and may sacrifice geometric generality. Recently, to improve the scalability of feed-forward 3D Gaussian Splatting models, ZProcess \cite{WeijieWang2025} leverages the Information Bottleneck principle to introduce a lightweight, architecture-agnostic module that enables existing feed-forward 3DGS methods to scale to more than 100 input views at 480p resolution on an 80 GB GPU. ReSplat \cite{HaofeiXu2025} proposes an iterative refinement framework that updates 3D Gaussians without explicitly computing gradients. Instead, it exploits the Gaussian splatting rendering error as a rich feedback signal, which guides a recurrent network to learn effective Gaussian updates. Overall, these works highlight that generalizable 3DGS remains fundamentally constrained by robust multi-view geometry inference without per-scene optimization.

\begin{figure*}[tbp]
  \centering
  \includegraphics[width=1.0\textwidth]{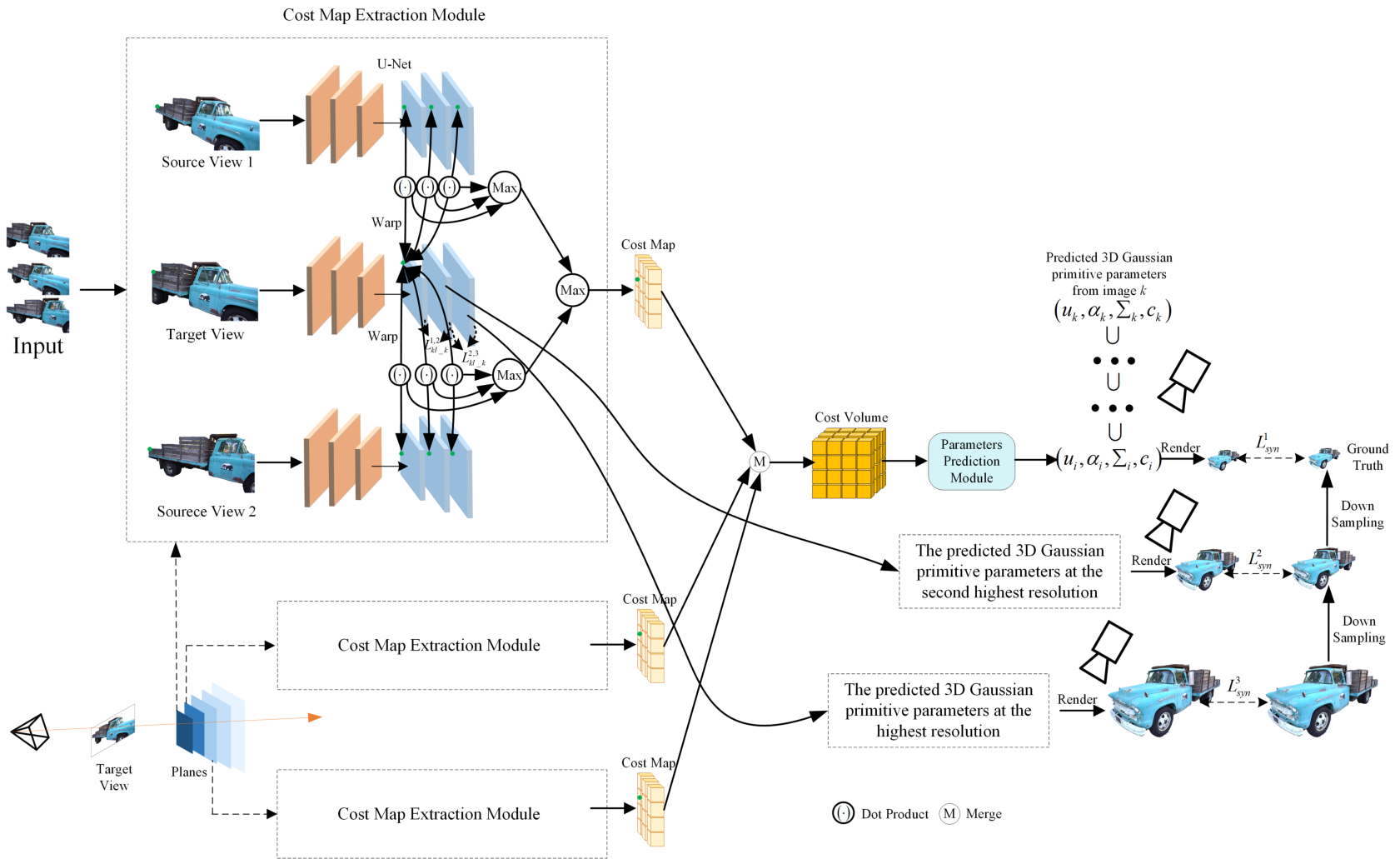}
  \caption{Overview of PMVSplat. For simplicity, we use a three-view setup as an example. We first extract multi-scale image features using a U-Net backbone. Based on these features, a cost volume is constructed via a plane-sweeping operation that warps source-view features into the target camera frustum. Feature correlations within the cost volume are formulated as cross-view feature matching, where features at the current scale are matched against those from all levels of the feature pyramid. At each scale, the resulting cost volume, together with the corresponding image features, is used to predict the parameters of 3D Gaussian primitives. Rendering is performed in a coarse-to-fine manner, where priors estimated at coarser scales are progressively propagated to finer scales through online distillation. 
}\label{f2}
\end{figure*}

\subsection{Handling Weak-Texture Scenes in NVS}

Weakly textured or textureless regions pose persistent challenges for both dense reconstruction and novel view synthesis (NVS). In classical MVS pipelines, ambiguous photometric cues lead to unreliable correspondence estimation and sparse reconstructions, motivating the use of hand-crafted similarity measures \cite{XingMei2011} and strong regularization schemes such as semi-global matching \cite{HeikoHirschmuller2008}. In NVS and 3DGS-based rendering, such geometric ambiguities often manifest as blurred details or structural artifacts in synthesized views. To address these issues, generalizable view synthesis methods, such as stereo-guided NeRF variants \cite{HaechanLee2024}, incorporate stereo matching priors to improve depth estimation in low-texture regions. However, these methods typically assume structured stereo inputs and degrade under wide-baseline or sparsely sampled views. Other approaches leverage feature-guided multi-view aggregation \cite{ShuChen2024} or self-supervised cross-view alignment \cite{YujiaoShi2021} to reinforce geometric consistency when photometric signals are weak, but at the cost of increased model complexity and large-scale training requirements. Additionally, methods that employ multi-scale global features \cite{GuangyuWang2024} can alleviate texture ambiguity to some extent, yet they introduce additional computational overhead and may oversmooth fine details when low-level texture cues are absent. Consequently, handling weak-texture scenes remains an open problem for generalizable NVS, particularly for explicit representations such as Gaussian splatting that critically depend on accurate geometry and appearance priors.

\section{Preliminary}
\label{sec:preliminary}

\subsection{3D Gaussian Splatting}
3D Gaussian Splatting (3DGS) represents a scene as a set of continuous volumetric primitives and enables efficient, fully differentiable rendering for novel view synthesis. Specifically, a scene is parameterized by a collection of anisotropic 3D Gaussian functions, whose parameters are explicitly optimized from multi-view observations. The spatial density of each Gaussian in world coordinates is defined as
\begin{equation}\label{eq1} 
{G_{3D}}\left( x \right) = \exp \left( { - {\textstyle{1 \over 2}}{{\left( {x - \mu } \right)}^T}{\sum ^{ - 1}}\left( {x - \mu } \right)} \right), 
\end{equation}
where $\mu$ denotes the 3D mean (center) of the Gaussian, typically initialized from sparse points reconstructed via Structure-from-Motion, and $\sum$ is a positive-definite covariance matrix that captures the anisotropic extent and orientation of the Gaussian. The covariance is parameterized as $\sum = {\bf{R}}{\bf{S}}{\bf{S}}^T{\bf{R}}^T$, where ${\bf{R}}$ and ${\bf{S}}$ denote rotation and scaling matrices, respectively.
For rendering, each 3D Gaussian is projected onto the image plane, yielding a corresponding 2D Gaussian ${G_{2D}}$. The projected mean is obtained via perspective projection:
$\mu ' = \left[ {{f_x}\frac{{{x^c}}}{{{z^c}}} + {c_x},\ {f_y}\frac{{{y^c}}}{{{z^c}}} + {c_y}} \right]$,
where $\left( {{f_x},{f_y}} \right)$ and $\left( {{c_x},{c_y}} \right)$ denote camera intrinsics, and $\left( {{x^c},{y^c},{z^c}} \right)$ are the camera-space coordinates of the Gaussian mean. The corresponding covariance is computed as
$\sum ' = {\bf{J}}{\bf{W}}\sum {\bf{W}}^T{\bf{J}}^T$,
where ${\bf{J}}$ is the Jacobian of the projection function and ${\bf{W}}$ denotes the world-to-camera transformation.
A tile-based rasterization pipeline is then employed to compute pixel colors via front-to-back alpha compositing:
\begin{equation}\label{eq2} 
{C_x} = \sum\limits_{i \in N} {{c_i}{\alpha _i}G_{2D}^i\left( x \right)\prod\limits_{j = 1}^{i - 1} {\left( {1 - {\alpha _j}G_{2D}^j\left( x \right)} \right)} } , 
\end{equation}
where ${\alpha _i}$ and ${c_i}$ denote the learnable opacity and color (parameterized by spherical harmonics) of the $i$-th Gaussian, respectively.
During optimization, 3DGS further incorporates adaptive densification and pruning strategies based on view-space gradient magnitudes, enabling efficient allocation of Gaussians to geometrically and photometrically complex regions, thereby improving rendering fidelity.

\section{Method}
\label{sec:method}

\subsection{Overview}

Given a set of input views $\left\{ {{I_i}} \right\}_{i = 1}^K$ along with their corresponding camera intrinsic matrix ${\bf{K}}$ and extrinsic parameters $\left( {{\bf{R}},{\bf{t}}} \right)$, our objective is to learn a mapping from multi-view images to a set of 3D Gaussian primitives $\left\{ {\left( {{\mu _j},{\alpha _j},{\sum _j},{c_j}} \right)} \right\}_{j = 1}^N$ through a feed-forward network with learnable parameters. Here, ${\mu _j},{\alpha _j},{\sum _j}$ and ${c_j}$ denote the 3D position, opacity, covariance, and color of the $j$-th Gaussian, respectively. An overview of the proposed generalizable Gaussian splatting framework is illustrated in Figure \ref{f2}. During training, each input image is alternately treated as the target view, while the remaining images serve as source views. This strategy yields $K$ training samples, each consisting of $K$ images with a single target view and $K$-1 source views.

\subsection{Feature Extraction and Cost Volume Construction}

To construct the cost volume, we first extract multi-view image features using a U-Net–style backbone, which can be instantiated with different architectures (e.g., CNNs or Transformers). Specifically, for each input sample, the network produces multi-scale feature maps $\left\{ {{F_i}} \right\}_{i = 1}^m$, where $m$ denotes the number of scales and each feature map has $c$ channels. Following MVSNet \cite{YaoYao2018}, we sample a set of depth planes and warp source-view features into the target-view coordinate system. Concretely, assuming the 3D scene is represented by $n$ fronto-parallel planes within predefined near and far bounds, we uniformly sample $n$ depth hypotheses $\left\{ {{d^i}} \right\}_{i = 1}^n$ in the inverse-depth domain. For a given depth plane $d$, a target-view pixel ${{\bf{x}}_t}$ is projected onto the source-view coordinate system as ${{\bf{\hat x}}_s} = H\left( d \right){{\bf{x}}_t}$ using a differentiable homography: 
\begin{equation}\label{eq3}
H\left( d \right) = {K_s} \cdot {R_s} \cdot \left( {I - \frac{{\left( {{t_t} - {t_s}} \right) \cdot {n_t}^T}}{d}} \right) \cdot {R_t}^T \cdot {K_t}^{ - 1},
\end{equation}
where $\left( {{K_s},{R_s},{t_s}} \right)$ and $\left( {{K_t},{R_t},{t_t}} \right)$ denote the camera intrinsics, rotations, and translations of the source and target views, respectively, and ${n_t}$ is the principal axis of the target camera. Given a target pixel feature ${{\bf{x}}_t}$, we obtain its corresponding multi-scale warped features in the source view by interpolating from each scale-specific feature map at location ${{\bf{\hat x}}_s}$. The feature correlation between the target and source views is then computed via dot product operation.

Existing MVS-based generalizable 3DGS methods \cite{YuedongChen2024}, \cite{TianqiLiu2024} compute cross-view correlations at a single (fine) scale and aggregate them using either the mean \cite{TianqiLiu2024} or variance \cite{YuedongChen2024} to form the cost volume. This strategy suffers from two limitations. First, computing correlations at a fixed scale implicitly assumes similar scene-to-camera distances across views, which is often violated in practice. Second, mean and variance are simple statistical operators whose discriminative power does not consistently improve as the number of input views increases. In contrast, the max operator preserves strongest matching response across scales. To address these issues, we introduce multi-scale feature matching to alleviate scale inconsistency, and adopt a max aggregation strategy to enhance discriminability across views. Specifically, for a target feature ${{\bf{f}}_t}$, we obtain its multi-scale warped source-view features $\left[ {{\bf{f}}_s^1, \cdots ,{\bf{f}}_s^n} \right]$, where ${\bf{f}}_s^i$ denotes the warped feature from the $i$-th scale. The correlation is computed as
\begin{equation}\label{eq4}
C = \max \left[ {\frac{{{{\bf{f}}_t} \cdot {\bf{f}}_s^1}}{{\sqrt c }}, \cdots ,\frac{{{{\bf{f}}_t} \cdot {\bf{f}}_s^n}}{{\sqrt c }}} \right],
\end{equation}
where $c$ is the channel dimension. Cross-view correlation is obtained by taking the maximum response over all source views. Aggregating the correlations of all pixels yields a per-depth cost map ${{\bf{C}}_d} \in {\mathbb{R}^{H \times W}}$. Stacking the cost maps across all depth hypotheses produces the final cost volume ${\bf{C}} = \left[ {{{\bf{C}}_{{d_1}}},{{\bf{C}}_{{d_2}}}, \cdots ,{{\bf{C}}_{{d_n}}}} \right] \in {\mathbb{R}^{H \times W \times n}}$.

\subsection{Parameters Prediction}

Following \cite{YuedongChen2024}, we adopt a similar strategy to predict the parameters of 3D Gaussian primitives. Specifically, we apply a softmax operation along the depth dimension to obtain per-view depth probability distributions. The cost volume is first normalized across all depth hypotheses, and the predicted depth is then computed as the expectation over depth, i.e., a weighted average of all depth candidates using the normalized probabilities. The Gaussian centers $\mu$ are obtained by unprojecting image pixels using the estimated depths and transforming them into the world coordinate system. The maximum probability is taken as the matching confidence and is passed through two convolutional layers to predict the opacity. In addition, the image features, feature volume, and original multi-view images are concatenated and fed into two further convolutional layers to estimate the covariance $\sum$ and color $c$, where $\sum$ is represented as a scaling matrix $s$ and a rotation matrix $R\left( \theta  \right)$, and $c$ is derived from the predicted spherical harmonic coefficients.

\subsection{Coarse-to-Fine Rendering}

Our feature extraction network follows a Feature Pyramid Network (FPN) \cite{TsungYiLin2017} design, producing a coarse-to-fine hierarchy of feature maps with increasing spatial resolution. In this work, we denote the pyramid levels as $\left\{ {{{\rm{P}}_1},{{\rm{P}}_2}, {{\rm{P}}_3}} \right\}$, corresponding to spatial resolutions $\left\{ {1/4{\rm{ }}, 1/2{\rm{ }}, 1} \right\}$ of the input image. Unlike standard approaches that construct a single cost volume from the top-level features, we build a cost volume pyramid consisting of three cost volumes derived from $\left\{ {{{\rm{P}}_1},{{\rm{P}}_2}, {{\rm{P}}_3}} \right\}$. At each pyramid level, we predict the parameters of 3D Gaussian primitives, synthesize a novel view at the corresponding resolution, and compute a supervision loss.

Inspired by the cascade cost volume in \cite{XiaodongGu2020}, we leverage the coarse-scale depth prediction to constrain the sampling range at the fine scale, thereby reducing the sampling interval and improving depth accuracy. Specifically, for a pixel in the target view, let the number of depth hypotheses, the sampling interval, and the predicted coarse-scale depth be denoted as ${n_h}$, ${d_{si}}$, and $\hat{d}$, respectively. At the fine scale, both the number of depth hypotheses and the sampling interval are reduced by half compared to those at the coarse scale. Consequently, the depth sampling range for this pixel is refined to $\left[ {\hat d - \left( {{n_h}/4} \right) \cdot \left( {{d_{si}}/2} \right),\hat d + \left( {{n_h}/4} \right) \cdot \left( {{d_{si}}/2} \right)} \right]$.

To further exploit the priors obtained at coarser levels, we introduce an online knowledge distillation mechanism to transfer information from coarse to fine scales. This mechanism encourages the feature distributions at finer scales to remain consistent with those at coarser scales. Given coarse- and fine-scale feature maps $\left( {{{\bf{f}}_c},{{\bf{f}}_f}} \right)$, we apply mean pooling with stride 2 to ${{\bf{f}}_f}$ to match the spatial resolution of ${{\bf{f}}_c}$ yielding ${\bf{f}}_f^{block}$. We then employ the KL divergence to model the distributional consistency between the two feature representations:
\begin{equation}\label{eq5}
L_{kl}^{c,f} = KL\left( {{{\bf{f}}_c},{\bf{f}}_f^{block}} \right).
\end{equation}

\begin{figure*}
  \centering
  \includegraphics[width = 7.0in]{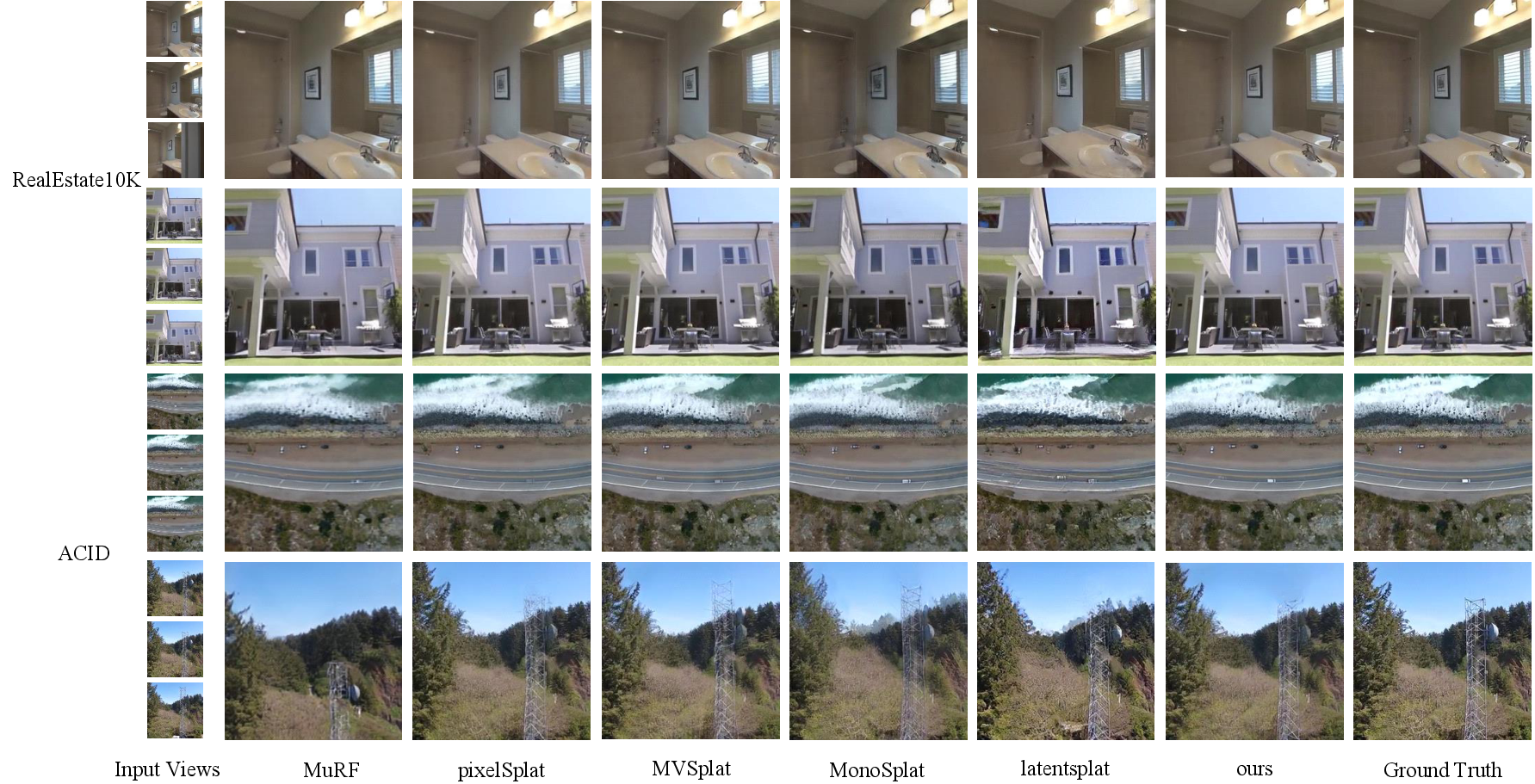}\\
  \caption{Qualitative visual comparisons of novel view synthesis on RealEstate10k and ACID datasets.
}\label{f3}
\end{figure*}

\begin{figure*}[tbp]
  \centering
  \includegraphics[width = 7.0in]{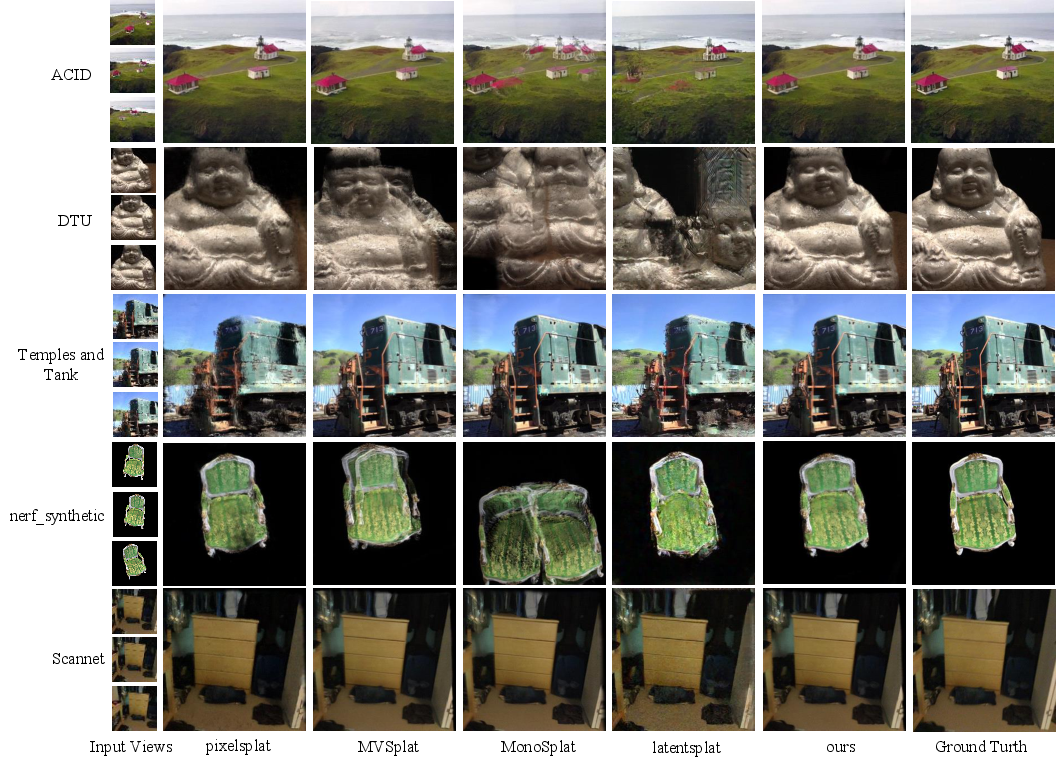}\\
  \caption{Visual comparisons of cross-dataset generalization.
}\label{f4}
\end{figure*}
 
\subsection{Training Loss}

Given $K$ input views, we construct $K$ training samples, each of which is independently processed by the network to predict a Gaussian pyramid consisting of $\left( {\frac{{h \times w}}{{4 \times 4}},{\rm{ }}\frac{{h \times w}}{{2 \times 2}},{\rm{ }}h \times w} \right)$ Gaussian primitives at three scales. Aggregating the predictions from all input samples at each scale results in ${\left. {K \times \frac{{h \times w}}{{s \times s}}} \right|_{s \in \left[ {4,2,1} \right]}}$ Gaussian primitives per level, which are then jointly rendered into the novel view using 3DGS \cite{BernhardKerbl2023}.

The overall training objective is defined as:
\begin{equation}\label{eq5}
\begin{array}{l}
L = \sum\limits_{i = 1}^m {{\lambda _i}L_{syn}^i}  + \sum\limits_{i = 1}^{m - 1} {\beta {L_{kl}}^i} ,\\
{L_{kl}}^i = \sum\limits_{k = 1}^K {L_{kl\_k}^{i,i + 1}} ,
\end{array}
\end{equation}
where $L_{syn}^i$ denotes the image synthesis loss at scale $i$, following the objective adopted in vanilla 3DGS \cite{BernhardKerbl2023}. It is defined as a weighted combination of the photometric loss ($L_1$) and the D-SSIM loss between the rendered image and its corresponding ground-truth image. $L_{kl\_k}^{i,i - 1}$ denotes the KL divergence between feature maps at scales $i$ and $i$-1, with view $k$ treated as the target view. The coefficients ${\lambda _i}$ and ${\beta}$ are scalar weights that balance the contributions of the multi-scale rendering losses and the cross-scale knowledge distillation terms, respectively.

\begin{table*}[htb]
\footnotesize 
\begin{center}
\begin{tabular}{p{1.5cm}p{0.7cm}p{1.2cm}|p{1.1cm}p{1.0cm}p{1.1cm}|p{1.1cm}p{1.0cm}p{1.1cm}|p{1.1cm}p{1.0cm}p{1.1cm}}
\hline
\cline{1-12}
\multirow{2}{*}{Method}  & 
\multirow{2}{*}{Time(s)} & 
\multirow{2}{*}{Param(M)} & 
\multicolumn{3}{c|}{2-view} & \multicolumn{3}{c|}{3-view} & \multicolumn{3}{c}{4-view} \\
\cline{4-12}
 & & & PSNR $\uparrow$ &	SSIM $\uparrow$ &	LPIPS $\downarrow$  & PSNR $\uparrow$ &	SSIM $\uparrow$ &	LPIPS $\downarrow$ & PSNR $\uparrow$ &	SSIM $\uparrow$ &	LPIPS $\downarrow$ \\
\hline

MVSplat &	0.034 	 & \underline{12.0} 	 & \underline{23.07} 	 & 0.809 	 & \underline{0.183} 	 & \underline{26.77} 	 & \underline{0.879} 	 & \underline{0.123} 	 & 25.55 	 & 0.880 	 & 0.127   \\
MonoSplat &	\underline{0.033} 	 & 35.3 	 & 19.51 	 & 0.674 	 & 0.257 	 & 23.63 	 & 0.784 	 & 0.179 	 & 23.53  & 0.789 	 & 0.179 \\
PixelSplat &	0.091 	 & 118.0 	& 20.12 	& 0.698 	& 0.327 	& 26.40 	& 0.873 	& 0.133 	& 25.84 	& 0.862 	& 0.147 \\
MuRF &	0.143 	& \textbf{5.3} 	& 18.25 	& 0.701 	& 0.337 	& 22.09 	& 0.822 	& 0.226 	& 23.07 	& 0.850 	& 0.203 \\
LatentSplat &	0.089 	& 187.0 	& 22.40 	& 0.763 	& 0.204 	& 23.12 	& 0.788 	& 0.186 	& 23.40 	& 0.798 	& 0.179  \\
VolSplat &	0.138 & 	55.0 & 	22.86 & 	\underline{0.811} & 	0.201 & 	26.60 & 	0.884 & 	0.132 & 	\textbf{28.08} & 	\textbf{0.907} & 	\textbf{0.111}   \\
\textbf{PMVSplat}  &	\textbf{0.029} 	& 17.40 	& \textbf{23.63}	& \textbf{0.830}	& \textbf{0.162}	& \textbf{27.23}	& \textbf{0.886}	& \textbf{0.117}	& \underline{26.51}	& \underline{0.892}	& \underline{0.119}  \\

\hline
\cline{1-12}

\end{tabular}
\end{center}
\caption{Quantitative results of generalization on the RealEstate10K test set. The best result is in bold, and the second-best one is in underlined. 2-view denotes the results measured under a 2-view input.}\label{t1}
\end{table*}

\begin{table*}[h]
\footnotesize 
\begin{center}
\begin{tabular}{p{2.1cm}|p{1.1cm}p{1.0cm}p{1.1cm}|p{1.1cm}p{1.0cm}p{1.1cm}|p{1.1cm}p{1.0cm}p{1.1cm}}
\hline
\cline{1-10}
\multirow{2}{*}{Method}  & \multicolumn{3}{c|}{2-view} & \multicolumn{3}{c|}{3-view} & \multicolumn{3}{c}{4-view} \\
\cline{2-10}
 & PSNR $\uparrow$ &	SSIM $\uparrow$ &	LPIPS $\downarrow$  & PSNR $\uparrow$ &	SSIM $\uparrow$ &	LPIPS $\downarrow$ & PSNR $\uparrow$ &	SSIM $\uparrow$ &	LPIPS $\downarrow$ \\
\hline

MVSplat & 22.31 	& 0.665 	& 0.257 	& 23.91 	& 0.694 	& 0.237 	& 24.07 	& 0.703 	& 0.231 \\
MonoSplat &	22.38 	& 0.686 	& 0.245 	& 24.62 	& 0.718 	& 0.222 	& 24.56 	& 0.727 	& 0.216 \\
PixelSplat &	16.95 	& 0.424 	& 0.492 	& \underline{28.40} 	& 0.850 	& \underline{0.145} 	& \textbf{27.96} 	& 0.845 	& \underline{0.162} \\
MuRF & 24.61 	& \textbf{0.820} 	& 0.242 	& 26.89 	& \textbf{0.870} 	& 0.196 	& \underline{27.41} 	& \textbf{0.881} 	& 0.189 \\
LatentSplat &	\textbf{24.71} 	& 0.726 	& \underline{0.231} 	& 25.40 	& 0.756 	& 0.211 	& 25.60 	& 0.768 	& 0.205 \\
VolSplat &	23.44 & 	0.708 & 	0.243 & 	25.09 & 	0.736 & 	0.220 & 	25.24 & 	0.744 & 	0.213 \\
\textbf{PMVSplat}  &	\underline{24.44}	& \underline{0.804}	& \textbf{0.178}		& \textbf{28.64} 	& \underline{0.851} 	& \textbf{0.138} 	& 26.40 	& \underline{0.856} 	& \textbf{0.144} \\

\hline
\cline{1-10}

\end{tabular}
\end{center}
\caption{Quantitative results of generalization on the ACID test set. The best result is in bold, and the second-best one is in underlined.}\label{t2}
\end{table*}

\begin{table*}[t]
\footnotesize 
\begin{center}
\begin{tabular}{p{2.1cm}p{0.9cm}|p{1.1cm}p{1.0cm}p{1.1cm}|p{1.1cm}p{1.0cm}p{1.1cm}|p{1.1cm}p{1.0cm}p{1.1cm}}
\hline
\cline{1-11}
\multirow{2}{*}{Method}   & \multirow{2}{*}{Setting} & \multicolumn{3}{c|}{ACID } & \multicolumn{3}{c|}{DTU} & \multicolumn{3}{c}{NeRF Synthetic} \\
\cline{3-11}
 & & PSNR $\uparrow$ &	SSIM $\uparrow$ &	LPIPS $\downarrow$  & PSNR $\uparrow$ &	SSIM $\uparrow$ &	LPIPS $\downarrow$ & PSNR $\uparrow$ &	SSIM $\uparrow$ &	LPIPS $\downarrow$ \\
\hline

MVSplat &  &	\underline{24.86} &	0.798	 & \underline{0.190}  & 10.60 & 0.254 & \underline{0.591}  & 17.31	& 0.482	& 0.259  \\
MonoSplat &  &	20.84	 & 0.649	 & 0.269  & 9.090 & 0.189	 & 0.687  & 13.45	& 0.372	& 0.431  \\
PixelSplat &  2-view & 19.69	 & 0.629	 & 0.381  & 10.89	 & 0.269  & 0.643  & 18.14	& 0.540	& 0.390  \\
MuRF &   & 23.51	 & \underline{0.804}	 & 0.275 & \textbackslash &  \textbackslash & \textbackslash  & \textbackslash  & \textbackslash  & \textbackslash \\
LatentSplat &	  & 24.46	 & 0.737	 & 0.226  & 9.180	 & 0.167	 & 0.699  & \underline{20.28}	& 0.302	& 0.336  \\
VolSplat & & 23.42 &	0.782 &	0.230 & \underline{11.28} &	\underline{0.349} &	0.615 & 19.82 &	\underline{0.628} &	\underline{0.217} \\
\textbf{PMVSplat} &  &	\textbf{25.41}	 & \textbf{0.814} &	\textbf{0.172}   & \textbf{13.73}	 & \textbf{0.456}	 & \textbf{0.414}   & \textbf{21.71}	& \textbf{0.719}	& \textbf{0.153} \\

\hline

MVSplat &  &	\underline{28.54}	 & 0.854	 & \underline{0.140}  & 11.05	 & 0.281	 & 0.577  & 17.34	&  0.446	& 0.295  \\
MonoSplat &  &	24.47 &	0.717	 & 0.217  & 9.391	 & 0.204	 & 0.678  & 12.96	& 0.301	& 0.481  \\
PixelSplat &  3-view &	27.62	 & 0.839	 & 0.162  & \underline{14.16}	 & 0.463	 & \underline{0.465}  & \textbf{23.22}	& \textbf{0.754}	& \underline{0.210} \\
MuRF &   & 25.94  & \textbf{0.864}  &	0.221 
 & \textbackslash &  \textbackslash & \textbackslash  & \textbackslash  & \textbackslash  & \textbackslash \\
LatentSplat &	  & 24.86	 & 0.755	 & 0.214  & 9.835	 & 0.184	 & 0.685  & 19.21	& 0.307	& 0.340 \\
VolSplat & & 28.34 &	\underline{0.860} &	0.152 & 13.37 &	\underline{0.467} &	0.521 & 20.75 &	0.624 &	\underline{0.210} \\
\textbf{PMVSplat} &  &	\textbf{28.85}	 & 0.858	 & \textbf{0.136}  & \textbf{14.38}	 & \textbf{0.502}	 & \textbf{0.391} & \underline{22.12}	& \underline{0.711}	& \textbf{0.168} \\
\hline

MVSplat &  &	26.45	 & 0.858	 & 0.142  & 11.64 & 0.279	 & 0.587  & 16.69	& 0.401	& 0.337 \\
MonoSplat &  &	24.24	 & 0.723	 & 0.216  & 9.813	 & 0.202	 & 0.680  & 12.51	& 0.249	& 0.525 \\
PixelSplat &  4-view & 27.18	 & 0.830	 & 0.178  & \underline{14.80}	 & \underline{0.457}	 & 0.490  & \textbf{22.28}	& \underline{0.616}	& 0.306  \\
MuRF &   & 26.60 & \underline{0.879} & 0.212 & \textbackslash &  \textbackslash & \textbackslash  & \textbackslash  & \textbackslash  & \textbackslash \\
LatentSplat &	  & 25.02	 & 0.766	 & 0.208  & 9.691	 & 0.180	 & 0.685  & 17.78	& 0.262	& 0.379 \\
VolSplat & & \textbf{29.57} &	\textbf{0.882} &	\textbf{0.131} & 14.79 &	\textbf{0.520} &	\underline{0.481} & 20.33 &	0.600 &	\underline{0.233} \\
\textbf{PMVSplat} &  &	\underline{27.53}	 & 0.867	 & \underline{0.137}  & \textbf{14.83}	 & \textbf{0.520}	 & \textbf{0.388}  & \underline{21.57}	& \textbf{0.706}	& \textbf{0.184} \\
\hline
\cline{1-11}

\end{tabular}
\end{center}
\caption{Quantitative results of cross-dataset generalization. Models trained on RealEstate10K are directly used to test on scenes from ACID, DTU, and NeRF Synthetic, without any further fine-tuning. The best result is in bold, and the second-best one is in underlined.}\label{t3}
\end{table*}

\begin{table}[t]
\footnotesize 
\begin{center}
\begin{tabular}{p{1.0cm}p{0.88cm}|p{0.6cm}p{0.6cm}p{0.6cm}|p{0.6cm}p{0.6cm}p{0.6cm}}
\hline
\cline{1-8}
\multirow{2}{*}{Method}   & \multirow{2}{*}{Setting} & \multicolumn{3}{c|}{Tanks and Temples} & \multicolumn{3}{c}{ScanNet} \\
\cline{3-8}
 & & PSNR &	SSIM &	LPIPS  & PSNR &	SSIM &	LPIPS  \\
\hline

MVSplat &  &	17.71	 & 0.623	& \underline{0.169}  & 21.66	& 0.653	& 0.288 \\
MonoSplat &  &	16.72	& 0.547	& 0.220 & \underline{22.14}	& 0.672	& \underline{0.283} \\
PixelSplat &  2-view &	15.72	& 0.403	& 0.420  & 20.79	& 0.645	& 0.415 \\
LatentSplat &  &	\underline{18.10}	& 0.522	& 0.280 & \textbf{23.23}	& \underline{0.680}	& 0.358 \\
VolSplat &  & \textbf{19.31} &	\underline{0.680} &	0.185 & 19.43 &	0.579 &	0.394 \\ 
\textbf{PMVSplat} &  &	18.05	& \textbf{0.681}	& \textbf{0.146} & 21.97	& \textbf{0.699}	& \textbf{0.262} \\

\hline

MVSplat &  &	17.98	& 0.623	& 0.173 & 22.16	& 0.660	& 0.275  \\
MonoSplat &  &	16.93	& 0.536	& 0.236 & 22.43	& 0.660	& 0.278  \\
PixelSplat &  3-view &	18.62	& 0.648	& 0.218 & \textbf{24.73}	& \textbf{0.790}	& \textbf{0.250} \\
 LatentSplat &  &	18.49	& 0.565	& 0.262 & \underline{23.23}	& 0.692	& 0.346 \\
 VolSplat &  & \textbf{19.73} &	\textbf{0.699} &	\underline{0.165} & 20.06 &	0.570 &	0.394 \\
\textbf{PMVSplat} &  &	\underline{18.66}	& \underline{0.696}	& \textbf{0.138} & 23.09	& \underline{0.708}	& \underline{0.252} \\
\hline

MVSplat &  &	17.81	& 0.622	& 0.181 & 22.11	& 0.648	& 0.291  \\
MonoSplat &  &	16.63	& 0.527	& 0.239 & 22.64	& 0.644	& 0.292  \\
PixelSplat &  4-view & \underline{18.35}	& 0.617	& 0.237 & \textbf{24.76}	& \textbf{0.780}	& \underline{0.268} \\
 LatentSplat &  &	18.09	& 0.540	& 0.277 & 23.49	& 0.693	& 0.337 \\
 VolSplat &  & \textbf{19.32} &	\underline{0.693} &	\underline{0.173} & 20.61 &	0.567 &	0.401 \\
\textbf{PMVSplat} &  &	18.31	& \textbf{0.702}	& \textbf{0.146} & \underline{23.72}	& \underline{0.704}	& \textbf{0.258} \\
\hline
\cline{1-8}

\end{tabular}
\end{center}
\caption{Quantitative results of cross-dataset generalization. Models trained on RealEstate10K are directly used to test on scenes from Tanks and Temples, and ScanNet, without any further fine-tuning. The best result is in bold, and the second-best one is in underlined.}\label{t4}
\end{table}

\section{Experiment}
\label{sec:experiment}

\subsection{Experimental Details}
\noindent
\textbf{Datasets:} Following MVSplat \cite{YuedongChen2024}, we evaluate PMVSplat on the large-scale RealEstate10K \cite{TinghuiZhou2018} and ACID \cite{AndrewLiu2021} datasets. RealEstate10K comprises indoor scenes collected from YouTube real estate tours, containing 67,477 training sequences and 7,289 test sequences, whereas ACID consists of aerial landscape videos with 11,075 training sequences and 1,972 test sequences. Both datasets provide estimated camera intrinsic and extrinsic parameters for each frame. For each test scene, we synthesize three target novel viewpoints. To assess cross-dataset generalization, we further apply the model trained on RealEstate10K \cite{TinghuiZhou2018} directly to the ACID \cite{AndrewLiu2021}, DTU \cite{HenrikAanæs2016}, NeRF Synthetic \cite{BenMildenhall2020}, Tanks and Temples \cite{ArnoKnapitsch2017}, and ScanNet \cite{AngelaDai2017} datasets. For each test scene, we select 20 nearby views, using 16 views as inputs and the remaining 4 views for evaluation. We report performance using three standard novel view synthesis metrics: PSNR, SSIM \cite{ZhouWang2004}, and LPIPS \cite{RichardZhang2018}.\vspace{3pt}\\
\noindent
\textbf{Training Details:} We implement our method using the widely adopted PyTorch deep learning framework. Feature representations are extracted by a Transformer consisting of six stacked self- and cross-attention layers, following the architecture in MVSplat \cite{YuedongChen2024}. All experiments are conducted on a single NVIDIA RTX 4090D GPU. The network is optimized using the Adam optimizer \cite{DiederikPKingm2014} for 300,000 iterations. The U-Net employs multi-scale feature resolutions of 256 $\times$ 256, 128 $\times$ 128, and 64 $\times$ 64. When constructing cost volumes, we uniformly sample 128 depth hypotheses for the first scale in all experiments. The loss weighting coefficients, $\lambda _1$, $\lambda _2$, $\lambda _3$ and $\beta$, are set to 0.6, 1.0, 1.4 and 0.5, respectively, throughout training. \vspace{3pt}\\
\noindent
\textbf{Baselines:} We compare PMVSplat against six state-of-the-art approaches, including one CVPR 2025 method (MonoSplat \cite{YifanLiu2025}), two ECCV 2024 methods (MVSplat \cite{YuedongChen2024} and LatentSplat \cite{ChristopherWewer2024}), two CVPR 2024 methods (PixelSplat \cite{DavidCharatan2024} and MuRF \cite{HaofeiXu2024}), and one ECCV 2026 (VolSplat \cite{wang2026volsplat}).

\begin{figure*}[tbp]
  \centering
  \includegraphics[width = 6.5in]{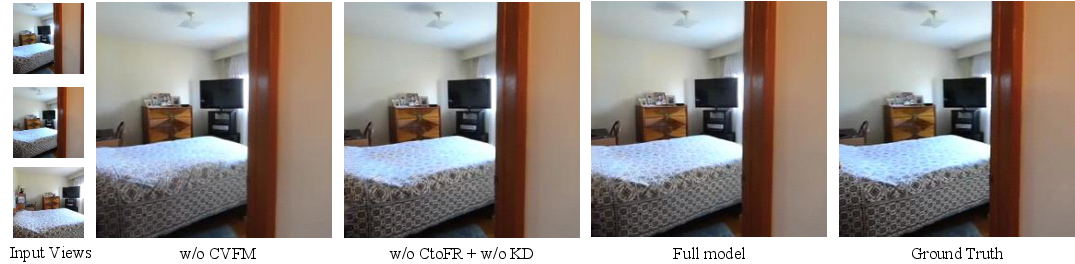}\\
  \caption{Qualitative results of ablation study. Only the full model can generate clean and sharp novel views.
}\label{f5}
\end{figure*}

\subsection{Results}
\noindent
\textbf{Image quality evaluation.} \vspace{2pt}\\
\noindent
The quantitative results on the RealEstate10K \cite{TinghuiZhou2018} and ACID \cite{AndrewLiu2021} benchmarks are reported in Tables \ref{t1} and \ref{t2}, respectively. On RealEstate10K, PMVSplat consistently outperforms all state-of-the-art methods across all evaluation metrics under varying numbers of input views. On ACID, PMVSplat likewise demonstrates competitive performance across the majority of evaluation metrics. Notably, PMVSplat exhibits substantially larger gains over its baseline, MVSplat \cite{YuedongChen2024}, highlighting the effectiveness of the proposed design. This improvement mainly stems from PMVSplat’s enhanced capability to resolve ambiguities in weakly textured regions, where MVSplat often fails. Qualitative comparisons are presented in Figure \ref{f3}. PMVSplat produces high-quality novel view synthesis results even under challenging scenarios, including regions with repetitive patterns (e.g., \textit{window frames} in the first row), weak textures (e.g., \textit{buildings} and \textit{roads} in the second and third rows), and pronounced photometric ambiguities (e.g., \textit{trees} in the fourth row). Overall, PMVSplat generates views with finer geometric and appearance details and significantly fewer visual artifacts, whereas competing methods exhibit noticeable degradations in these regions. As shown in Table \ref{t1}, in addition to achieving state-of-the-art performance, our method attains the fastest inference speed among all compared models while maintaining a compact architecture with only 17.4M parameters. It ranks as the third most lightweight approach and introduces only a marginal increase of 5.4M parameters over MVSplat. This compact design makes the model well suited for deployment on memory-constrained devices.\vspace{2pt}\\
\noindent
\textbf{Cross-dataset generalization evaluation.}\vspace{2pt}\\
\noindent
To evaluate the generalization capability of PMVSplat, we conduct five cross-dataset evaluations. Models trained exclusively on RealEstate10K are directly tested on five additional datasets without any fine-tuning. Quantitative results are summarized in Tables \ref{t3} and \ref{t4}. As shown, PMVSplat consistently achieves substantial improvements across all evaluation metrics and target datasets, and attains state-of-the-art performance on ACID and DTU. Notably, PMVSplat significantly outperforms MVSplat across all metrics, as the mean-based aggregation used in MVSplat becomes less discriminative in scenes with severe ambiguities. In contrast, PMVSplat adopts a max aggregation strategy and performs coarse-to-fine novel view rendering, which effectively enhances feature discriminability and mitigates texture ambiguity. Figure \ref{f4} presents qualitative comparisons, demonstrating that PMVSplat renders competitive novel views even when the target datasets exhibit camera distributions and visual appearances that differ substantially from those of the training data.

\subsection{Ablation Study}
We conduct ablation studies on the RealEstate10K dataset to evaluate the effectiveness of PMVSplat, with results reported in Table \ref{t5} and Figure \ref{f5}. In particular, we analyze the contributions of cross-view feature matching and the max-aggregation strategy in constructing the 3D cost volume by incrementally incorporating these components. A comparison between the first and four rows of Table \ref{t5} indicates that the incorporation of a coarse-to-fine strategy with online knowledge distillation further enhances performance, resulting in an additional PSNR gain of 0.48 dB and a reduction of 0.008 in LPIPS. Furthermore, the third row of Table \ref{t5} demonstrates that cross-view feature matching plays a critical role in performance improvement, yielding a PSNR gain of 0.1 dB, an SSIM increase of 0.005, and a reduction of 0.001 in LPIPS. The comparison between the second and third rows of Table \ref{t5} shows the effectiveness of max aggregation. The effectiveness of all proposed modules is further corroborated by the qualitative results in Figure \ref{f5}.

\begin{table}[t]
\footnotesize
    \centering
    \begin{tabular} {p{3.5cm}p{1.2cm}p{1.2cm}p{1.2cm}}
        \hline
        Method  & PSNR$\uparrow$ & SSIM$\uparrow$ & LPIPS$\downarrow$ \\
        \hline
        w/o CtoFR + w/o KD &	26.75 &	0.878 & 0.125 \\
        w/o CVFM w/o max &	27.13  & 0.881  & 0.118 \\
       w/o CVFM w/ max &	27.20  & 0.886  & 0.118 \\
        Full model & 27.23 & 0.886	& 0.117  \\
        \hline
    \end{tabular}
    \caption{Ablation experiments. Term “CVFM” denotes cross-view feature matching strategy, term “CtoFR” denotes coarse-to-fine rendering, and term “KD” represents online knowledge distillation.}
    \label{t5}
\end{table}

\section{Conclusion}
\label{sec:Conclusion}
We present PMVSplat, a novel MVS-based generalizable Gaussian splatting framework built upon a hierarchical architecture. Unlike standard approaches that construct cost volumes solely from top-level feature maps—capturing fine-grained geometric details but lacking high-level semantics—PMVSplat performs cross-scale feature matching during cost volume construction. This design substantially improves the accuracy of the estimated Gaussian primitive centers. Leveraging the resulting multi-scale 3D cost volume pyramids, PMVSplat synthesizes novel views in a coarse-to-fine manner, which effectively mitigates depth ambiguities in weak-texture regions. Extensive experiments demonstrate strong cross-dataset generalization and show that PMVSplat significantly outperforms existing generalizable methods.

\ifCLASSOPTIONcaptionsoff
  \newpage
\fi



%

\bibliographystyle{IEEEtran}
\bibliography{main}

%








\begin{IEEEbiography}[{\includegraphics[width=1in,height=1.25in,clip,keepaspectratio]{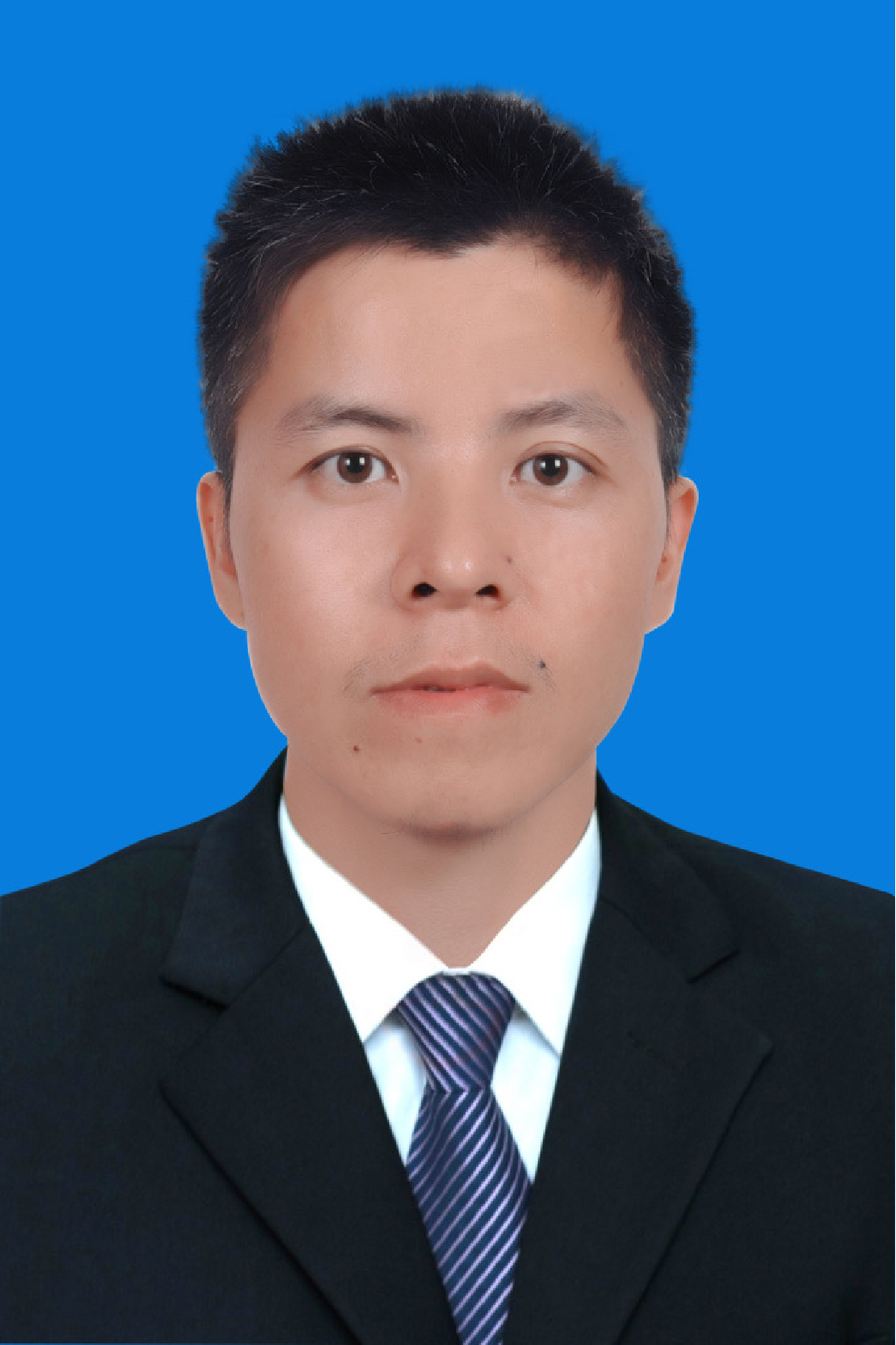}}]%
{Shu Chen} received the Ph.D. degree from Central South University, ChangSha,
China, in 2008. He is currently a Professor with the School of Computer Science, Xiangtan University, China. His research interests
include computer vision, 3D scene reconstruction, and novel view synthesis.
\end{IEEEbiography}

\begin{IEEEbiography}[{\includegraphics[width=1in,height=1.25in,clip,keepaspectratio]{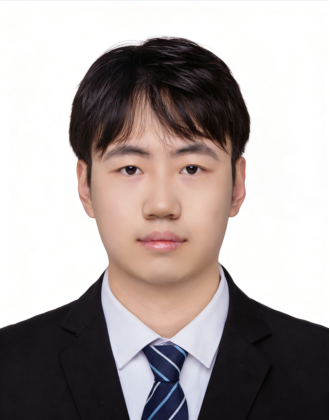}}]%
{Mengze Jia} received the B.S. degree in Computer Science and Technology from Xinagtan University, China, in 2024. He is currently
pursuing the master's degree in Computer Application Technology. His research interests
include novel view synthesis.
\end{IEEEbiography}

\end{document}